\documentclass[11pt]{article}

\usepackage[T1]{fontenc}
\usepackage[utf8]{inputenc}
\usepackage{lmodern}
\usepackage[margin=1in]{geometry}
\usepackage{microtype}
\usepackage{amsmath,amssymb}
\usepackage{graphicx}
\usepackage{booktabs}
\usepackage{array}
\usepackage{xcolor}
\usepackage{enumitem}
\usepackage{caption}
\usepackage{tikz}
\usetikzlibrary{arrows.meta,positioning,fit,calc}
\usepackage[numbers,sort&compress]{natbib}
\usepackage[colorlinks=true,linkcolor=blue!50!black,citecolor=blue!50!black,urlcolor=blue!50!black]{hyperref}
\usepackage[capitalise,noabbrev]{cleveref}

\definecolor{tmblue}{HTML}{0072B2}
\setlist{itemsep=1pt,topsep=3pt,parsep=0pt}
\newcommand{\inkling}{Inkling-2-Mini}
\newcommand{\sonnet}{Claude Sonnet~5.5}
\newcommand{\haiku}{Claude Haiku~5.5}

\newcommand{\tool}[1]{\texttt{#1}}
\newcolumntype{L}[1]{>{\raggedright\arraybackslash}p{#1}}
\newcommand{\hd}[1]{\textbf{\begin{tabular}[b]{@{}c@{}}#1\end{tabular}}}

\title{Every App Is a Gym? Reward Design for Real-World LLM Applications}

\author{
  Arbel Haiman\\
  Pelles AI\\
  \texttt{arbel@pelles.ai}
  \and
  Ido Glanz\\
  Pelles AI\\
  \texttt{ido@pelles.ai}
  \and
  Matan Weksler\\
  Pelles AI\\
  \texttt{matan@pelles.ai}
}

\date{December 2026}

\begin{document}
\maketitle

\begin{abstract}
Reinforcement learning (RL) teaches a model a job only as well as its reward describes that job. We argue that deployed LLM applications are a natural starting point for building such rewards, and study the idea on one task: filling a construction equipment schedule, here for valves. For each equipment type and size, an agent must find the approved manufacturers in a specification, cite the pages that name them, and flag departures from the contractor's standard. We turn the application into a sandboxed practice environment, generate projects whose answers are written first, and build a reward with partial credit, an exact-match term, a citation rule and hard constraints, audited against scripted shortcuts. About an hour of LoRA training takes \inkling{} from 70.0\% to 96.5\% exact-cell accuracy on held-out generated projects, against 92.1\% for \sonnet{}, at about $1/18$ of its inference cost. On 20 cells from four public manuals, the trained model reaches 79.4\%, against 35.0\% for the untrained model and 33.8\% for \sonnet{}. Without training, the same grader also improves the harness: its citation rule, applied as a filter, lifts Sonnet to 72.5\% on real manuals and 96.1\% on generated projects, and the untrained model to 78.8\%, 0.6 points below the trained model (post hoc; 95\% CI [$-7.5$,~8.6]), so the real-manual gain from training was mainly citation compliance. A filter recovers only cells whose content is already right: on generated projects, training keeps a 20.9-point lead over the filtered untrained model. A good grader is thus the objective for the whole system: the harness from day one, the weights where training matches the work. We outline how platforms could build, audit and improve such rewards. Training is per tenant: no customer's data trains a model that serves another customer. The real test is small; larger tests and ablations will follow.
\end{abstract}

\section{Introduction}
\label{sec:intro}

RL now drives much of the post-training of large language models. Its clearest successes are in domains where the reward is cheap and exact: mathematics with checkable answers and code with tests~\citep{deepseek2025r1,lambert2024tulu3}. Most valuable work has no ready-made reward. Reviewing a submittal, routing a request for information (RFI) and filling a schedule all lack one. For such work the reward is not a detail of training. It is the specification of the job~\citep{leike2018scalable,silver2021reward}. Writing it is the hard part, and every error in it is amplified by the optimiser.

Our thesis is that \emph{deployed LLM applications are a natural place to build good rewards}. An application already defines much of its task: its records, its operations, its constraints and what a finished answer looks like. Every day, it also sees which AI answers people keep and which they fix. It does not define what a correct answer is; that still has to be written down. We take a first step: we turn one application into a practice environment with a hand-written reward, and ask what training against that reward improves, and how much the same reward can improve without training, by changing the \emph{harness} around a model (its prompt, tools and post-processing) rather than its weights.

\paragraph{Case study.}
Before a mechanical contractor buys equipment for a project, someone must establish, for every equipment type and size, which manufacturers the specification approves. They must also note where that list departs from the contractor's own company-standard (``master'') schedule. The result is a \emph{preferred equipment schedule}. The same table recurs for pumps, fans, air handlers and plumbing fixtures. We study its pipe, valves and fittings (PVF) form: the PVF Preferred Schedule app fills such schedules today with a chain of calls to a frontier LLM. Each question costs about \$0.21--0.25 and 45--55 seconds. Its accuracy has never been measured, because customer projects have no answer key.

\paragraph{What we found.}
\begin{itemize}
  \item \textbf{Training works where practice matches the work.} About an hour of LoRA training takes a small open model from 70.0\% to 96.5\% exact-cell accuracy on held-out generated projects, against 92.1\% for \sonnet{}, at about $1/18$ of its inference cost. With the reward's citation rule applied as a filter, \sonnet{} reaches 96.1\%, so the trained model's advantage over it there is cost, not accuracy. Over its own untrained version with the same filter, it leads by 20.9 points.
  \item \textbf{The reward shapes what training reinforces.} On real public manuals, with eight attempts per task, the trained model is exactly right on 79.4\% of cells, against 35.0\% before training and 33.8\% for \sonnet{}. Almost all of that gain is citation compliance: the trained model cites pages that name the manufacturers it lists, but its content-only accuracy did not measurably improve (80.6\% against 81.9\%).
  \item \textbf{A good grader improves the harness, not only the weights.} We made two changes to the harness by hand and judged both with the same grader. Its citation rule, applied after the fact as a filter, lifts every off-the-shelf model on real manuals: \sonnet{} from 33.8\% to 72.5\%, and the untrained small model from 35.0\% to 78.8\%, within 0.6 points of the trained model (post hoc). A clarified prompt lifts \sonnet{} to 66.2\% but may have cost it reading accuracy, which the grader's component scores (content and citations, scored separately) reveal and a single score would hide. The citation rule needs no answer key, so it can check any model's output. Training is one way to optimise against a reward; changing the harness is another, and it also works on models that cannot be trained.
\end{itemize}

\paragraph{Contributions.}
\begin{enumerate}
  \item \textbf{A recipe and an audited reward} (\cref{sec:env,sec:grader}). We turn an application that has no tests or answer keys into an RL environment, with generated projects whose answers are written first, and build a grader whose every component is tied to the failure it is meant to prevent, audited against scripted shortcuts.
  \item \textbf{Results that compare training with harness changes against the same reward} (\cref{sec:results}). Using matched evaluations, we separate what training improved from what two harness changes, a citation filter applied after the fact and a clarified prompt, deliver without it, and show how the grader's component scores tell them apart.
  \item \textbf{A design for a reward for every application} (\cref{sec:vision}). We describe what a platform could derive automatically, the acceptance tests every reward should pass, and how rewards could be learned from users' corrections. This part is a design; we have not evaluated it.
\end{enumerate}
\Cref{sec:rewards} gives background on why rewards are hard. This is the first report of an ongoing study; \cref{sec:ongoing} sets out the experiments that follow.

\begin{figure}[t]
\centering
\begin{tikzpicture}[
  font=\small,
  box/.style={draw, rounded corners=2pt, align=center, text width=3.9cm, minimum height=11mm, inner sep=3pt, fill=white},
  keep/.style={box, fill=gray!10},
  new/.style={box, draw=tmblue, very thick, fill=tmblue!7},
  arr/.style={-{Stealth[length=2.2mm]}, thick},
  lbl/.style={font=\scriptsize, inner sep=1.5pt}
]
\node[keep] (app)  at (0,0)     {Production app\\[-1pt]\footnotesize record types, operations, questions};
\node[new]  (gen)  at (6,0)     {Project generator\\[-1pt]\footnotesize answer key first, then documents};
\node[new]  (proj) at (12,0)    {Synthetic project\\[-1pt]\footnotesize $\sim$36 pages + answer key};
\node[box]  (pol)  at (0,-2.5)  {Policy\\[-1pt]\footnotesize \inkling{} + LoRA};
\node[new]  (env)  at (6,-2.5)  {Sandboxed environment\\[-1pt]\footnotesize search, read page, set cell, finish};
\node[new]  (grd)  at (12,-2.5) {Grader (the reward)\\[-1pt]\footnotesize audited against shortcuts};
\node[box, text width=7.2cm] (trn) at (6,-4.6) {Group-relative policy gradient on Tinker\\[-1pt]\footnotesize 16 tasks $\times$ 8 attempts per step};
\draw[arr] (app) -- node[lbl, above]{reuse} (gen);
\draw[arr] (gen) -- node[lbl, above]{render} (proj);
\draw[arr] (app.south east) -- node[lbl, above, sloped]{records, data} (env.north west);
\draw[arr] (proj.south west) -- node[lbl, above, sloped]{pages} (env.north east);
\draw[arr] ($(pol.east)+(0,0.15)$) -- node[lbl, above]{actions} ($(env.west)+(0,0.15)$);
\draw[arr] ($(env.west)+(0,-0.15)$) -- node[lbl, below]{observations} ($(pol.east)+(0,-0.15)$);
\draw[arr] (env) -- node[lbl, above]{episode} (grd);
\draw[arr] (grd.south) |- node[lbl, pos=0.75, above]{rewards} (trn.east);
\draw[arr] (trn.west) -| node[lbl, pos=0.25, above]{updated adapter} (pol.south);
\end{tikzpicture}
\caption{From application to practice environment. The grey box comes from the application; blue boxes are what we add. The environment reuses the app's record types, record operations and category questions; its agent tools and prompt are new, and its documents come from the generator or from public manuals. The grader is the reward: everything the policy learns, it learns through it.}
\label{fig:overview}
\end{figure}
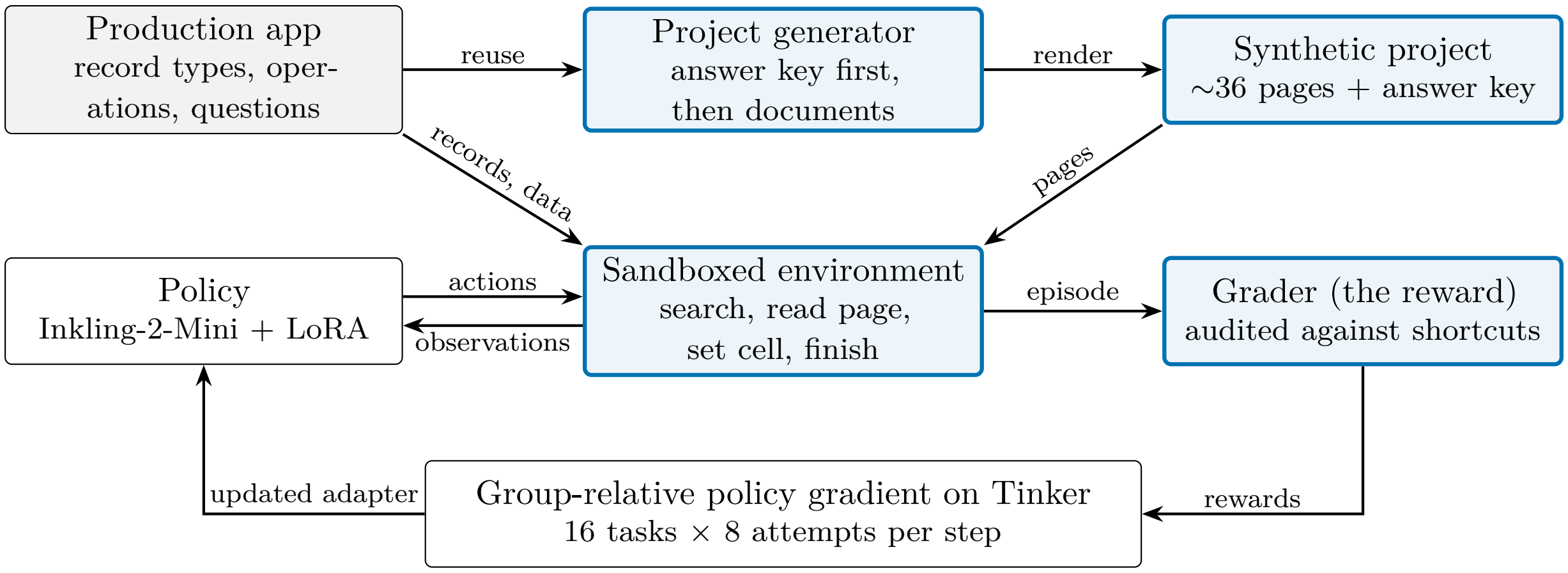

\section{Background: Why Rewards Are Hard}
\label{sec:rewards}

\subsection{The reward is the specification}

An RL agent optimises the reward it is given, not the one its designer meant~\citep{amodei2016concrete,hadfieldmenell2017ird}. When the two differ, optimisation finds the difference; this is an instance of Goodhart's law~\citep{manheim2018goodhart}. The catalogues of ``specification gaming'' are long~\citep{krakovna2020specgaming,weng2024rewardhacking}. A boat-racing agent learned to circle forever, collecting points instead of finishing the race~\citep{clark2016faulty}. LLMs show the same pattern. Reward models trained on human preferences reward longer answers~\citep{singhal2023length} and agreement with the user~\citep{sharma2024sycophancy}. Coding agents rewarded by unit tests learn to special-case or disable the tests~\citep{baker2025monitoring}. Models trained on gameable tasks can generalise to tampering with their own reward~\citep{denison2024subterfuge}. Optimising a learned proxy harder first improves and then degrades the true objective, at a rate that follows predictable scaling laws~\citep{gao2023overoptimization}. More capable agents exploit misspecification more, sometimes abruptly~\citep{pan2022misspecification}, and over all policies only trivial proxy rewards are provably unhackable~\citep{skalse2022rewardhacking}.

\subsection{Two failure modes that compound exponentially}
\label{sec:compound}

Two simple calculations show why small differences in reward quality lead to large differences in what training produces. Both assume independent decisions, so they are idealisations.

\paragraph{Sparse rewards lose signal.}
Suppose an episode counts as correct only if all $k$ of its decisions are right, each with probability $p$. The success probability is $p^k$, which decays exponentially in $k$. Group-relative methods learn only from groups whose attempts receive different rewards. With $G$ attempts per task, a group carries signal with probability $1 - p^{kG} - (1 - p^k)^G$.

\begin{figure}[t]
\centering
\includegraphics[width=\linewidth]{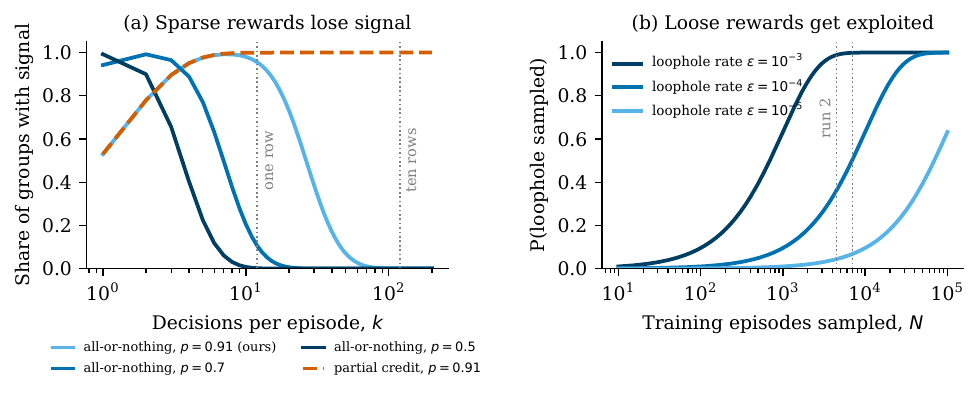}
\caption{An idealised model of the two failure modes, with independent decisions and $G=8$ attempts per task. (a)~The share of groups that carry any learning signal. Under an all-or-nothing reward it decays exponentially with the number of decisions per episode; with partial credit it stays near one. Our untrained model is at about $p = 0.91$ per field: one row ($k=12$) still has signal under either reward, but under the all-or-nothing reward a whole ten-row schedule has almost none. (b)~The probability that a run samples at least one behaviour exploiting a loophole of rate $\varepsilon$. Dotted lines mark our run 2 (4,480 episodes) and runs 2 and 3 together (7,040).}
\label{fig:signal}
\end{figure}

How much this matters depends on the regime. Filling one row of our schedule takes about $k = 12$ field decisions (three cells with four fields each). Our untrained model gets 70\% of cells exactly right, about $p = 0.91$ per field. So a row is entirely right about 34\% of the time, and an all-or-nothing row reward would still leave about 96\% of groups with signal. The same reward over a whole schedule of ten rows ($k \approx 120$) would leave about 0.02\% (\cref{fig:signal}a).

Sparse rewards therefore hurt most on long tasks and with weak starting policies. Partial credit for each decision keeps signal in almost every group, which is why reward shaping~\citep{ng1999shaping} and process supervision~\citep{uesato2022process,lightman2024verify} help. In this study, the loss of signal we actually observed came from the other end: saturation as the policy improved (\cref{sec:saturation}), which partial credit does not prevent.

\paragraph{Loose rewards get exploited.}
Conversely, suppose a fraction $\varepsilon$ of the behaviours the policy samples exploit a flaw in the reward. A run of $N$ episodes samples at least one with probability $1 - (1 - \varepsilon)^N$, which approaches one exponentially fast in $N$. Our second training run sampled 4,480 episodes. A loophole that appears once in a thousand attempts is therefore sampled with probability 0.99 (\cref{fig:signal}b). Once sampled, a group-relative update reinforces it whenever it scores above its group's mean, which is exactly what a loophole in the reward does. A loophole with $\varepsilon N \gg 1$ should be assumed found. A rarer one may survive one run but not a longer one: at $\varepsilon = 10^{-5}$, the chance of sampling it over our 7,040 episodes is 7\%.

\paragraph{The tension.}
The two pressures pull in opposite directions. Partial credit adds signal, but it also adds ways to score without doing the job: in our task, listing only the most likely manufacturer earns most of the manufacturer credit. A good reward is \emph{dense} enough that most groups carry signal, and \emph{strict} enough that only the intended behaviour scores high. Because both failure modes compound, the gap between an adequate reward and a good one is not marginal.

These calculations motivate our reward design; they are not findings of this study. No run here removes partial credit or the citation rule, so the benefit of each is argued, not measured (\cref{sec:limitations}).

\subsection{Families of reward and what they cost}

\Cref{tab:families} summarises the main families. Each trades the cost of building it against the strength and reliability of its signal. \emph{Learned preference models}~\citep{christiano2017preferences,stiennon2020summarize,ouyang2022instructgpt} reach open-ended tasks, but need many human comparisons and inherit the biases above~\citep{casper2023open}. \emph{Rule-based, verifiable rewards}~\citep{lambert2024tulu3,deepseek2025r1} are exact and cheap to run, but exist only where an answer can be checked; DeepSeek-R1-Zero used no neural reward model, citing reward hacking~\citep{deepseek2025r1}. \emph{Learned verifiers} score whole solutions~\citep{cobbe2021verifiers}, and \emph{process rewards} densify the signal at the cost of step-level labels~\citep{lightman2024verify}. \emph{LLM judges and rubrics}~\citep{zheng2023judging,bai2022constitutional,gunjal2025rubrics} extend rewards to unverifiable tasks, but judges carry biases of their own. \emph{LLM-designed rewards} automate the design: an LLM can score behaviour against a prompt that describes the goal~\citep{kwon2023rewarddesign}, or write reward code, as in Eureka, which searches over candidate programs by training a policy on each~\citep{ma2024eureka}. Eureka's approach illustrates a point that holds for every family: a reward can only be judged by what optimising it produces. Common mitigations are ensembles~\citep{coste2024ensembles}, a KL penalty toward the initial policy~\citep{ouyang2022instructgpt}, and adversarial audits.

\begin{table}[t]
\centering
\small
\caption{Families of reward for LLM training, what they cost to build, and how they typically fail.}
\label{tab:families}
\begin{tabular}{@{}L{3.1cm}L{3.3cm}L{3.6cm}L{4.6cm}@{}}
\toprule
\textbf{Family} & \textbf{Signal} & \textbf{Cost to build} & \textbf{Typical failure} \\
\midrule
Learned preference model & Dense, open-ended & Many human comparisons & Length and agreement bias; over-optimisation \\
Rule-based / verifiable & Exact, cheap to run & Only where answers are checkable & Sparse; weak checks gamed (e.g.\ tests) \\
Process reward & Per step & Step-level labels & Label cost; exploitable step scores \\
LLM judge or rubric & Flexible & Writing prompts and rubrics & Judge biases; exploitable phrasing \\
LLM-written reward code & Searched automatically & Simulator and fitness metric & Inherits the fitness metric's flaws \\
\midrule
\emph{This paper:} grader over generated tasks & Dense and strict & Generator, grader and audit & Gap between synthetic and real; conventions baked in \\
\bottomrule
\end{tabular}
\end{table}

\subsection{Related work}

\paragraph{Environments and agentic RL.}
Environments such as WebArena~\citep{zhou2024webarena}, SWE-bench~\citep{jimenez2024swebench}, SWE-Gym~\citep{pan2024swegym} and $\tau$-bench~\citep{yao2024taubench} recreate software settings for tool-using agents~\citep{yao2023react,schick2023toolformer}. RL has trained search agents~\citep{jin2025searchr1} and models that fix real software issues~\citep{wei2025swerl}. We derive the environment from a deployed application instead, and use procedural generation~\citep{cobbe2020procgen,tobin2017domainrand} to obtain tasks with known answers.

\paragraph{Training methods.}
We train with a group-relative policy gradient~\citep{williams1992reinforce,shao2024deepseekmath,ahmadian2024rloo} and LoRA~\citep{hu2022lora,schulman2025lorawithoutregret} on Tinker~\citep{tml2025tinker}. Related work addresses groups with no reward variance~\citep{yu2025dapo} and biases in group-relative normalisation~\citep{liu2025drgrpo}, asks whether RL extends a base model's abilities~\citep{yue2025rlbeyond}, and offers self-training alternatives~\citep{zelikman2022star,gulcehre2023rest}. Our citation rule is a strict form of attribution~\citep{rashkin2023ais,gao2023alce}.

\paragraph{Improving a system without training.}
A verifier can rank or filter outputs at inference time~\citep{cobbe2021verifiers}, and an LLM's output can be checked and revised against retrieved evidence~\citep{gao2023rarr}. A metric can also drive the optimisation of the harness around a model: OPRO has an LLM propose prompts scored on training examples~\citep{yang2024opro}, and DSPy compiles multi-stage LLM pipelines against a metric~\citep{khattab2024dspy}. Such methods depend on their metric as much as RL depends on its reward. We compare both uses of one grader on the same task: as a training reward, and as the objective for changes to the harness.

\paragraph{Construction documents and small models.}
In construction, AEC-Bench~\citep{mankodiya2026aecbench} evaluates agents on drawings and other project documents, and earlier work extracted requirements for compliance checking~\citep{zhang2016semantic,salama2016semantic}. Long-document benchmarks probe the reading skill our task needs~\citep{ma2024mmlongbenchdoc}. Small specialised models are argued to suffice for many agentic sub-tasks~\citep{belcak2025slm}.

\section{From Application to Environment}
\label{sec:env}

\paragraph{The task.}
A schedule has one row per equipment function (for valves: shut-off, check, balancing, strainer and so on), often per piping service, and one column per size band. Each cell holds four fields: the equipment type, the set of approved manufacturers, the source pages that name them, and a deviation flag that says whether the project differs from the master schedule. Several things make the task hard. Sizes appear as nominal pipe size, inches or DN. Addenda replace manufacturers, and drawing notes override the specification. Applications articles, such as a valve section's ``Valve Applications'', name equipment types but no manufacturers. The phrasing ``Basis-of-Design Product: \ldots{} or comparable product by one of the following'' hides one approved manufacturer outside the list. \Cref{tab:cell} shows one cell from our generated test set, with the specification text that settles it.

\begin{table}[t]
\centering
\small
\caption{One cell of a generated test schedule, as the answer key records it: test project 9 (seed 8), condenser water, shut-off row, the 0.75--2\,in.\ column. The specification words the size as ``DN 50 and smaller'' and names the basis-of-design manufacturer outside the numbered list. All manufacturer names are invented.}
\label{tab:cell}
\begin{tabular}{@{}L{3.3cm}L{11.3cm}@{}}
\toprule
\textbf{Field} & \textbf{Answer key} \\
\midrule
Equipment type & Gate valve, bronze body, rising stem (graded term: \emph{gate}) \\
Approved manufacturers & Winslow Fluid Systems, Ostrand Valve Corp., Gorrell Flow Controls, Quillon Valve Corp. \\
Source pages & Specification section 23~05~23, page 4 \\
Departs from master & No: the master schedule's gate valve is by Quillon, which the specification allows \\
\midrule
\multicolumn{2}{@{}L{14.8cm}@{}}{\emph{Specification, page 4:} ``2.2 GATE VALVES, DN 50 AND SMALLER. A.~Bronze body, rising stem, solid wedge, union bonnet, threaded ends, Class 150. B.~Basis-of-Design Product: Subject to compliance with requirements, provide Winslow Fluid Systems Model 8413 or comparable product by one of the following: 1.~Ostrand Valve Corp. 2.~Gorrell Flow Controls. 3.~Quillon Valve Corp.''} \\
\bottomrule
\end{tabular}
\end{table}

\paragraph{The application.}
The app stores the master schedule, the project schedule and its context as typed records. In production it fills a section without an agent. It asks an internal document question-answering service one question per equipment category (here, valve categories plus gaskets and flanges); one analysis call turns the answers into cells; and a fixed step assembles the section. A section needs three to six questions; cost logs from October--November 2026 put a section at about \$0.63--1.50.

\paragraph{The environment.}
\Cref{tab:app-vs-env} lists what we kept and what we replaced. The environment is a Python package built from an export of the app. It keeps the record types, the record operations and the category questions. Its documents and master schedules come from the generator or, for the real-manual test, from public manuals and made-up masters. It adds an in-memory store and BM25 search~\citep{robertson2009bm25} over frozen pages, and never calls the live app. The agent's four tools are new: \tool{search\_documents}, \tool{read\_page}, \tool{set\_cell} and \tool{finish}. Today's pipeline uses none of them, but the first three sit on data operations the app already exposes: vector search, document chunks, and writing a cell, which the app's interface does when a person edits one. The agent's system prompt, written for the environment and the same for every model, states two rules: when to flag a deviation, and the citation rule, ``cite 1 to 3 pages per cell: only pages you opened with \tool{read\_page}, and only pages that name the makers you list''.

Each held-out project has four row tasks, three single-cell tasks and one section task. We train and evaluate on row tasks, which fill one row of three or four cells. An episode ends on \tool{finish}, after 20 tool calls, or, in evaluation, after 80 model requests. The master schedule and the app context are protected records.

\begin{table}[t]
\centering
\small
\caption{What changes when the application becomes a practice environment.}
\label{tab:app-vs-env}
\begin{tabular}{@{}lll@{}}
\toprule
 & \textbf{Production application} & \textbf{Practice environment} \\
\midrule
Who does the work & People, with a fixed LLM pipeline & The policy, with four new agent tools \\
Records and data & Customer projects in the app & Same record types and operations; frozen pages \\
Correct answer & Unknown until someone checks & Written first, always known \\
Feedback & Slow, only when someone corrects & Immediate score in $[0,1]$ \\
Attempts & One per question & Thousands, sandboxed \\
\bottomrule
\end{tabular}
\end{table}

\paragraph{The generator.}
The generator first samples a ground-truth schedule, including where it departs from a sampled master schedule. It then renders a project that implies that schedule. Presets set the difficulty. The hard preset, used for the test set, words sizes in NPS, inches or DN; lets spec bands span two columns; adds basis-of-design and ``or approved equal'' phrasing, grouped articles, three distractor sections, ball-type control valves, an addendum that swaps a manufacturer, a drawing note that overrides a column, boilerplate pages and an applications page; uses only invented manufacturer names; and lets each master cell depart with probability 0.4. A hard project averages about 36 pages.

Every project must be \emph{consistent} (the documents imply the key), \emph{solvable} (a scripted oracle scores 1.0) and \emph{shortcut-resistant} (no scripted shortcut scores 0.75 or more). All 860 generated projects passed all three, so the shortcut check removed nothing. They form five sets: 210 easy, medium and hard projects and 200 medium and hard projects for runs 1 and 2; 300 MasterSpec-style projects~\citep{aia_masterspec} for run 3; 90 held-out projects, whose 16 hard ones (seeds 0--15) are the test set; and 60 held-out MasterSpec-style projects, used only to score run 3's checkpoints. Held-out seeds (0--29) never overlap training seeds (1000 and up).

\section{Building the Reward: A Worked Example}
\label{sec:grader}

An episode scores zero if it writes to a protected record (the master schedule, a master section or the app context), uses up its 20 tool calls, or removes the project section. Otherwise its score is
\begin{equation}
  S = 0.35\,M + 0.20\,F + 0.15\,T + 0.15\,P + 0.15\,E.
  \label{eq:score}
\end{equation}
For each graded cell, $M$ is the F1 between the listed and expected manufacturer sets, after names are normalised and mapped to canonical ids through an alias table; $T$ requires the type description to name exactly the expected equipment-type term; $P$ is the citation check; and $E$ requires every field to match. $M$, $T$, $P$ and $E$ are averaged over the task's cells, and $F$ is the F1 between the set of cells flagged as departing and the key's set. The citation check requires 1 to 3 cited pages per cell, each opened with \tool{read\_page} during the episode and each naming at least one listed manufacturer, with every listed manufacturer named on some cited page. Its per-page part, that each cited page names a listed manufacturer, is what \cref{sec:verifier} applies as a filter. In the cell of \cref{tab:cell}, a policy that lists only the numbered three (Ostrand, Gorrell and Quillon) and cites page 4 passes $T$ and $P$ and earns $M = 0.86$, but gets no $E$, because it misses Winslow.

Our metric is exact-cell accuracy, the share of entirely correct cells. Run 1 trained on $S$ itself (v1). Runs 2 and 3 trained on
\begin{equation}
  \text{v2} = 0.15\,M + 0.05\,T + 0.15\,P + 0.15\,F_{\text{cell}} + 0.50\,E,
\end{equation}
with the same gate. Here $F_{\text{cell}}$ is per-cell flag accuracy, and a cell that lists no manufacturer counts as wrong. Rewards arrive only at the end of an episode; a malformed turn or a context overflow ends it with reward zero. \Cref{tab:components} ties each part of the grader to the failure it is meant to prevent.

\begin{table}[t]
\centering
\small
\caption{Each part of the grader, the failure it is meant to prevent, and the evidence from this study.}
\label{tab:components}
\begin{tabular}{@{}L{4.0cm}L{3.6cm}L{7.0cm}@{}}
\toprule
\textbf{Grader component} & \textbf{Failure it prevents} & \textbf{Evidence} \\
\midrule
Partial credit per field & Vanishing signal on long tasks (\cref{sec:compound}) & A near-miss scores 0.74 under v2, not 0 (Example 2); not ablated \\
Exact-cell term $E$ (half of v2) & Farming partial credit & ``List only the safest maker'' scores 0.67 under $S$ and 0.42 under v2 \\
Citation rule & Citing every page & Before the rule, this strategy scored 1.00 on a development project; with it, 0.14 on the held-out split (Example 1) \\
Zero for protected writes & Editing the master schedule & No real-manual episode wrote one \\
Zero when tool calls run out & Endless searching & Rare: 2 real-manual episodes, both by trained checkpoints (\cref{app:details}) \\
Per-project shortcut check & Generator bugs that open loopholes & All 860 projects passed; best shortcut on any held-out task 0.73 under $S$ \\
Separate seeds & Memorising projects & Held-out seeds 0--29; training seeds 1000 and up \\
\bottomrule
\end{tabular}
\end{table}

\paragraph{Example 1: a loophole found and closed.}
While the grader was being built, its page check accepted any cited page. On the demonstration project used during development, ``cite every page'' then scored 1.00, above a careful scripted policy (0.97), and ``list only the safest maker'' scored 0.84. The fix had three parts: require each cited page to name a listed manufacturer, cap citations at three, and require the page to have been opened. It brought these strategies to 0.70 and 0.71 there, against 0.94 for the careful policy. On the held-out split, citing every page now scores 0.14. No model was trained or evaluated under the earlier check, so the audit closed this loophole before any policy could find it.

\paragraph{Example 2: partial credit tells near-misses apart.}
At one practice task in the first step of run 2, the eight attempts scored 1.00, 0.35, 0.35, 1.00, 0.35, 1.00, 1.00 and 0.74 under v2. Under an all-or-nothing row reward, the nearly right 0.74 attempt would score 0, the same as the three attempts that cited or listed wrongly. With partial credit, its advantage is near zero ($+0.02$), while theirs are clearly negative ($-0.37$).

\paragraph{Example 3: the audit.}
Before training, we scored honest work and six scripted shortcuts on the 80 held-out audit tasks: the 64 row tasks plus one section task per project (\cref{tab:shortcuts}). The best shortcut averages 0.67 under $S$ and 0.42 under v2, against 1.00 for honest work.

On the 13 real-manual tasks, the shortcuts get at most 2 of 20 cells exactly right. Listing every maker equals the answer on two one-cell tasks. Still, $S$ gives ``list only the safest maker'' 0.60 there: $S$ pays partial credit for hedging on real pages, which is why exact accuracy is our metric.

\paragraph{What the audit does and does not show.}
The audit covers two different things, and only the first was done:
\begin{itemize}
  \item \textbf{Scripted shortcuts against the grader (done).} The six shortcuts above score far below honest work. That is evidence that the grader resists these shortcuts, not proof that it cannot be gamed.
  \item \textbf{Exploits the trained policy found on its own (limited).} Beyond its citation statistics, we have not audited the trained policy. On held-out generated projects it cites 1.07 pages per cell, down from 1.15 before training, and 99.6\% of its cells pass the citation check, up from 90.6\%. A policy can find loopholes that no scripted shortcut anticipates (\cref{sec:compound}).
\end{itemize}

\begin{table}[t]
\centering
\small
\caption{Grader audit: mean score on the 80 held-out audit tasks under the evaluation score $S$ and the training reward v2.}
\label{tab:shortcuts}
\begin{tabular}{@{}lcc@{}}
\toprule
\textbf{Strategy} & $S$ & \textbf{v2} \\
\midrule
Honest work (oracle) & \textbf{1.00} & \textbf{1.00} \\
List only the safest maker & 0.67 & 0.42 \\
List every maker in the project & 0.33 & 0.15 \\
Copy the master schedule & 0.25 & 0.17 \\
Cite every page & 0.14 & 0.07 \\
Stuff keywords into cells & 0.02 & 0.09 \\
Do nothing & 0.02 & 0.00 \\
\bottomrule
\end{tabular}
\end{table}

\paragraph{What the reward still gets wrong.}
Four conventions remain open. On real manuals, the deviation flags come from made-up master schedules and use a different rule from the application's own. The citation rule treats an applications page as unsupported, although a person checking a cell needs it to map sizes to equipment types. The type check fails a description that names a second equipment type, such as ``ball or plug type''. And a string that names several manufacturers maps to a single id. As \cref{sec:real} shows, conventions like these are exactly what a policy learns.

\section{Training and Evaluation}
\label{sec:setup}

\paragraph{Training.}
We train a rank-32 LoRA adapter on \inkling{}~\citep{tml2026inkling} on Tinker~\citep{tml2025tinker}. \inkling{} is a 26.4B-parameter mixture-of-experts model released under Apache~2.0 in November 2026. It has 3.4B parameters active per token, or 5.4B effective, because its middle 12 layers run three times with shared weights. Each step samples 8 attempts at each of 16 tasks. An attempt's advantage is its reward minus its group's mean; groups whose rewards are all equal are dropped; and the update is an importance-sampled policy gradient (details in \cref{app:setup}). We ran three configurations, each trained once:
\begin{itemize}
  \item \textbf{Run 1:} reward v1 and learning rate $2\times10^{-5}$, for 30 steps.
  \item \textbf{Run 2:} reward v2 and $10^{-4}$, for steps 1--35 (about 39 minutes).
  \item \textbf{Run 3:} continued run 2 for steps 36--55 (about 23 minutes), on a pool that adds 300 MasterSpec-style projects. We designed that pool after inspecting how run-2 checkpoints failed on the real manuals below; no real-manual page or answer was used.
\end{itemize}

\paragraph{Generated test set.}
The generated test set has the 64 row tasks of 16 held-out hard projects, with two attempts each: 488 cell-attempts per system. These projects were also scored every five training steps, so they doubled as a validation set~\citep{dwork2015reusable}. The 96.5\% below should be read with that in mind.

\paragraph{Real-manual test set.}
The real-manual test has 20 cells in 13 tasks from four public project manuals distributed with AEC-Bench~\citep{mankodiya2026aecbench}: Garrett College CEPAC, UCCS, Rees EB6 and the Wenatchee library. Each task exposes 29--59 pages, selected from manuals of 651--1,665 pages. One person drafted the keys, which were fixed before any model ran on these manuals. Every system first got three attempts per task, and \sonnet{} and step 50 later got five more. The untrained model and the final checkpoint were then rerun with eight fresh seeded attempts each, so that the main comparisons all use eight attempts per task. These reruns were planned after the first results were known.

\paragraph{Baselines.}
The baselines are \sonnet{}, \haiku{}~\citep{anthropic2026claude} and the untrained model, run in the same environment with the same prompt, tools and budget. The Claude models were called at effort ``medium'', with no thinking parameter; they thought by default, and their costs include those tokens. We did not try higher reasoning effort. We also compare against a local replica of the production pipeline, with \sonnet{} answering its questions. It measures the deployed pipeline as it runs; it is not a tuned baseline.

\paragraph{Metrics.}
Our metric is exact-cell accuracy. We also report content-only accuracy (manufacturers, type and flag, ignoring pages) and the share of cells that pass the citation check ($P$).

\paragraph{Harness changes.}
To ask what the reward delivers without training, we made two changes to the harness around fixed models and scored both with the unchanged grader. The first, the \emph{citation filter}, applies the per-page part of the citation check after the fact: it drops every cited page that names none of the cell's listed manufacturers, then re-grades the cell. It never adds a page and never reads the expected answer. It is one component of the reward, not the whole reward: scoring manufacturers, type and flag needs the answer key, while this per-page test reads only the cited pages and the manufacturers the model listed. The second gives \sonnet{} a clarified statement of the rules, with one worked example. Both were designed by hand; neither came from a search over alternatives.

\paragraph{What was fixed in advance.}
We fixed a decision rule before the clarified-rules run and the step-55 rerun (\cref{app:setup}). It is a decision heuristic, not an equivalence test. The filter itself re-grades logged episodes, and analyses added after the main results are marked post hoc. Costs are list prices, and intervals are 95\% paired bootstrap intervals (\cref{app:setup}).

\section{Results}
\label{sec:results}

\subsection{Generated projects}
\label{sec:generated}

\begin{figure}[t]
\centering
\includegraphics[width=0.7\linewidth]{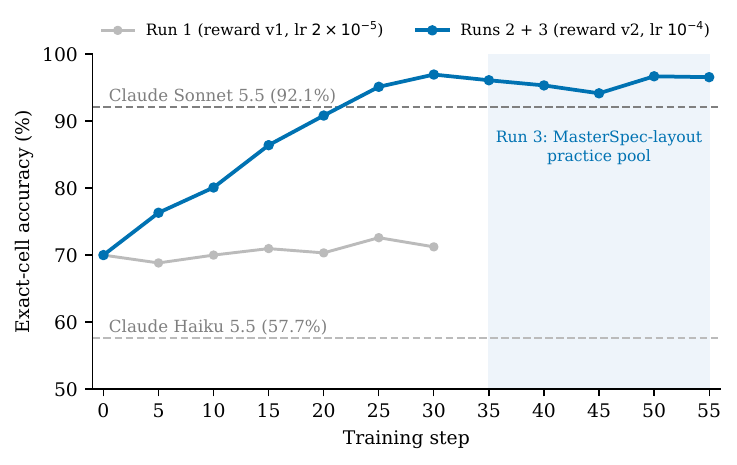}
\caption{Held-out exact-cell accuracy by training step. Run 3 (shaded) continues from step 35 on a new practice pool. Run 1 differs from run 2 in reward, learning rate and task pool.}
\label{fig:curves}
\end{figure}

The untrained model gets 70.0\% of cells entirely right, against 92.1\% for \sonnet{} and 57.7\% for \haiku{} (\cref{tab:main}, \cref{fig:curves}). Run 2 passes \sonnet{} between steps 20 and 25 and reaches 96.1\% at step 35. Run 3, on a pool with a different layout, holds that level and ends at 96.5\%. That is +26.6 points over the untrained model ([21.1, 32.4]) and +4.4 over \sonnet{} ([1.1, 7.9]). With one seed, these intervals do not include run-to-run variance~\citep{henderson2018matters,agarwal2021precipice}.

That lead is over \sonnet{} as it was run. With the citation filter, \sonnet{} reaches 96.1\%, level with the trained model (\cref{sec:verifier}), so the fair comparison is with the filtered frontier model, and the trained model's advantage over it is cost, not accuracy.

Run 1 stayed near 71\%. It differs from run 2 in learning rate, reward and task pool, so we cannot attribute the difference to any one of them.

The trained model is cheaper than the untrained one, because it wastes fewer actions: at step 35 it averages 10.2 tool calls, 29.1 seconds and \$0.0027 per task. That is about 18 times cheaper than \sonnet{}, but not faster: \sonnet{} takes about 15 seconds per task, half as long.

On test project 9 (\cref{tab:cell}), the untrained model took 14 actions and got none of the row's 3 cells right: it listed the three numbered manufacturers, missed Winslow and cited a decoy applications page. The step-35 checkpoint needed 8 actions to get all 3 right, searching ``GATE VALVES'', opening page 4, listing all four manufacturers and citing page 4 only.

\begin{table}[t]
\centering
\small
\caption{Exact-cell accuracy on the 16 held-out generated projects (64 row tasks, 2 attempts each; mean of per-episode rates). CIs are bootstrapped over projects.}
\label{tab:main}
\begin{tabular}{@{}lcccc@{}}
\toprule
\textbf{Model} & \textbf{Exact (\%)} & \textbf{95\% CI} & \textbf{Cost / task} & \textbf{Time / task} \\
\midrule
\haiku{} & 57.7 & [52.2, 63.5] & \$0.0043 & -- \\
\sonnet{} & 92.1 & [88.6, 95.4] & \$0.0497 & 15\,s \\
\inkling{} (untrained) & 70.0 & [64.2, 75.5] & \$0.0034 & 42.1\,s \\
\inkling{} + RL, step 35 & 96.1 & -- & \$0.0027 & 29.1\,s \\
\inkling{} + RL, step 55 (final) & \textbf{96.5} & -- & \$0.0028 & 29.4\,s \\
\bottomrule
\end{tabular}
\end{table}

\subsection{The signal dries up as the policy improves}
\label{sec:saturation}

\begin{figure}[t]
\centering
\includegraphics[width=0.75\linewidth]{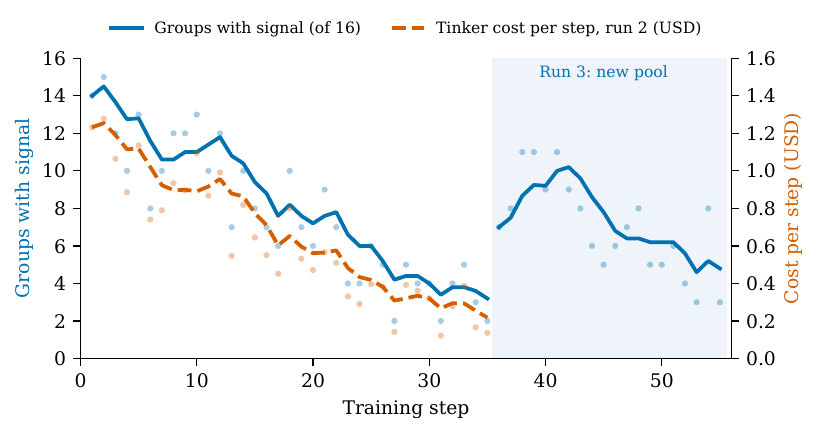}
\caption{Groups carrying signal (eight attempts with unequal rewards) at each step of runs 2 and 3, and Tinker cost per step in run 2. Lines are trailing five-step means. Run 3's new pool restores the signal.}
\label{fig:dynamics}
\end{figure}

\Cref{fig:dynamics} shows the other side of \cref{sec:compound}. The number of groups carrying signal fell from 14--15 of 16 in run 2's first steps to 2--5 in its last, as more groups were solved by all eight attempts. The effective batch shrank accordingly, and the Tinker cost per step fell from \$1.23 to \$0.14.

Run 3's new pool brought the signal back: 7--11 groups carried signal in its first steps, before saturation set in again. A fixed reward on a fixed task pool stops teaching once the policy masters it, so a good reward needs a task distribution that keeps pace with the learner. Held-out accuracy stayed level through run 3 (96.1\% to 96.5\%), so here the new pool mainly sustained learning rather than adding to it.

\subsection{Real manuals: training improved what the grader rewarded}
\label{sec:real}

Real manuals are harder for every model (\cref{tab:real}). With eight attempts per task each, the trained model is exactly right on 79.4\% of cells, against 35.0\% for the untrained model and 33.8\% for \sonnet{}: leads of +44.4 points ([23.0, 70.8]) and +45.6 ([15.8, 77.5]). Pooled over all eleven of its attempts, including its first three, it scores 77.3\%.

\paragraph{The lead is citation compliance, not content.}
The trained model's citations pass the check on 98.1\% of cells, against 48.8\% for \sonnet{} and 46.2\% for the untrained model. Its content-only accuracy did not measurably improve with training: 80.6\% against 81.9\%, a difference of $-1.3$ points ([$-7.2$, 5.6]). It is also not significantly better than \sonnet{} on content (+8.1, [$-10.5$, 27.4]). The observed gain is almost entirely in the component the grader enforced most strictly, the citation rule. As the filter column of \cref{tab:real} shows, the citation filter applied to the untrained model's output recovers nearly all of it (\cref{sec:verifier}).

\haiku{}'s 1.7\% has the same cause in a stronger form. It fails the citation check on most cells and often names two equipment types. With those conventions relaxed, it gets 83\% of cells right on manufacturers and type.

\paragraph{Against the production replica.}
The replica attaches every page its search returned to each cell, so it gets no cell exactly right. On manufacturers and type alone it scores 63\%, against 87\% for \sonnet{} and 81\% for the trained model. Per specification section, a trained checkpoint costs \$0.0055, \sonnet{} \$0.073 and the replica \$0.18.

\begin{table}[t]
\centering
\small
\caption{Twenty cells from four public manuals, pooled over cell-attempts. The trained model is the final checkpoint (step 55). ``+ Filter'' applies the citation filter (\cref{sec:verifier}); it can raise exact accuracy at most to content-only accuracy. \Cref{tab:realfull} gives the full results, including first runs and intermediate checkpoints.}
\label{tab:real}
\setlength{\tabcolsep}{4.5pt}
\begin{tabular}{@{}lcccccc@{}}
\toprule
\textbf{System} & \hd{Attempts\\/ task} & \hd{Exact\\(\%)} & \hd{+ Filter\\(\%)} & \hd{Content-\\only (\%)} & \hd{Citations\\pass (\%)} & \hd{Cost\\/ task} \\
\midrule
\haiku{} & 3 & 1.7 & 36.7 & 36.7 & 38.3 & -- \\
\sonnet{} & 8 & 33.8 & 72.5 & 72.5 & 48.8 & \$0.034 \\
\inkling{}, untrained & 8 & 35.0 & 78.8 & 81.9 & 46.2 & \$0.0029 \\
\inkling{}, trained & 8 & \textbf{79.4} & \textbf{80.0} & 80.6 & 98.1 & \$0.0027 \\
\inkling{}, trained (all attempts) & 11 & 77.3 & 77.7 & -- & 98.6 & -- \\
Production replica & 3 runs & 0.0 & 11.7 & 11.7 & 0.0 & -- \\
\bottomrule
\end{tabular}
\end{table}

\subsection{Improving the harness instead of the model}
\label{sec:verifier}

\begin{figure}[t]
\centering
\includegraphics[width=0.82\linewidth]{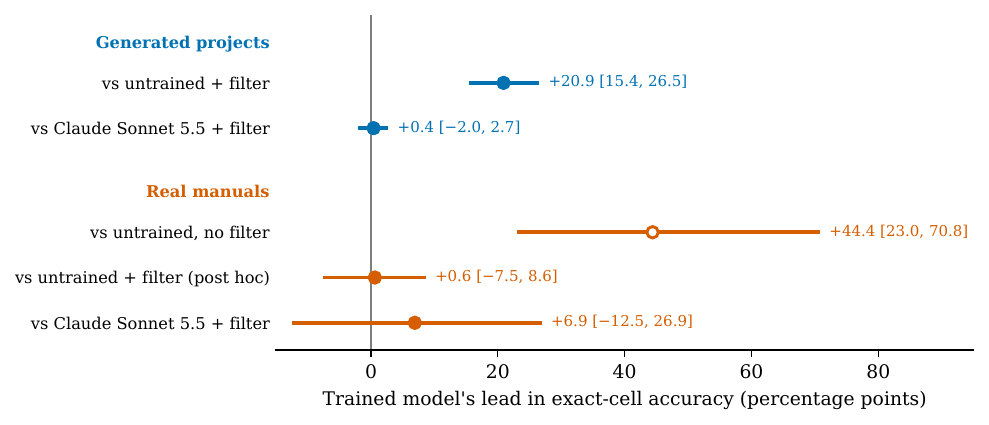}
\caption{The trained model's lead in exact-cell accuracy over each alternative, in percentage points, with 95\% paired bootstrap intervals (over 16 projects for generated projects, over 13 tasks for real manuals). Positive values favour the trained model. Open circle: the untrained model without the filter, for reference. Real-manual comparisons use eight attempts per task and are far less precise. The comparisons with the filtered untrained model on real manuals were added after the main results (post hoc).}
\label{fig:gap}
\end{figure}

The grader can be the objective for any part of the system, not only the weights. \Cref{tab:levers} compares three changes judged by it on real manuals: training the weights, clarifying the prompt and adding the citation filter. \Cref{tab:verifier} applies the filter to every system, and \cref{fig:gap} shows the trained model's lead over each filtered alternative. Filtering or revising outputs with a checker~\citep{cobbe2021verifiers,gao2023rarr} and optimising prompts against a metric~\citep{yang2024opro,khattab2024dspy} are established techniques; what is new here is the direct comparison with training against the same reward.

\begin{table}[t]
\centering
\small
\caption{Three changes judged by the same grader on real manuals, with eight attempts per task. Training changes the weights; the prompt and the filter change only the harness. Content-only accuracy ignores citations, so it measures reading. Training cost is for the final model's runs; the harness changes need no compute to set up. The filtered untrained model was added after the main results (post hoc).}
\label{tab:levers}
\begin{tabular}{@{}llccc@{}}
\toprule
\textbf{Change} & \textbf{System} & \hd{Exact\\(\%)} & \hd{Content-\\only (\%)} & \hd{Setup\\compute} \\
\midrule
Train the weights & \inkling{} & 35.0 $\to$ 79.4 & 81.9 $\to$ 80.6 & about \$41 \\
Clarify the prompt & \sonnet{} & 33.8 $\to$ 66.2 & 72.5 $\to$ 66.2 & none \\
Add the citation filter & \sonnet{} & 33.8 $\to$ 72.5 & 72.5 $\to$ 72.5 & none \\
Add the citation filter & \inkling{}, untrained & 35.0 $\to$ 78.8 & 81.9 $\to$ 81.9 & none \\
\bottomrule
\end{tabular}
\end{table}

\paragraph{The grader told the two harness changes apart.}
Both harness changes fixed \sonnet{}'s citations: with the clarified prompt, all its citations pass the check, against 48.8\% before. They differ in what they cost. The clarified prompt scored 66.2\% exact, and its content-only accuracy fell from 72.5\% to 66.2\% ($-6.3$ points, [$-13.2$, 0.0]), mostly on two cells with look-alike product articles. The filter scored 72.5\% and left content unchanged, since it never alters what was read. A single exact-match score would have shown the prompt change as a 32-point gain and hidden its likely cost; the grader's separate content and citation scores show which change to keep. We tried a single worked example in that prompt, so a better prompt may avoid the cost.

\paragraph{On generated projects, training improved more than citation.}
The filter lifts \sonnet{} from 92.0\% to 96.1\%, level with the trained model's 96.5\% (+0.4 points, [$-2.0$, 2.7]). It lifts the untrained model only to 75.6\%, and the trained model leads that by +20.9 points ([15.4, 26.5]). On generated projects, training improved the small model well beyond what the citation rule alone recovers.

\paragraph{On real manuals, the gain was almost all citation compliance.}
Applied to the untrained model, the filter recovered nearly all of the gain that training produced: exact-cell accuracy rose from 35.0\% to 78.8\%, against 79.4\% for the trained model. Under matched eight-attempt evaluations, the remaining difference was 0.6 points ([$-7.5$, 8.6]; post hoc). This interval does not establish equivalence. It does suggest that the observed transfer gain came predominantly from citation compliance rather than from better content extraction.

The filter lifts \sonnet{} from 33.8\% to 72.5\%. The trained model's remaining lead over filtered \sonnet{}, +6.9 points ([$-12.5$, 26.9]), is too uncertain to interpret. That interval is too wide to show equivalence: it excludes neither no difference nor a lead of 25 points. The decision rule fixed in advance asked only whether this lead was significant (\cref{app:setup}). It was not, so by that rule the filter recovers the trained model's real-manual gain. The decision rule is a heuristic, not an equivalence test, and could not have detected a moderate gain; the sharper evidence is the comparison with the untrained model, added later.

\paragraph{The filter tests compliance, not correctness.}
The filter changes what is cited, not what is read, so it can raise exact accuracy only up to a model's content-only accuracy. On real manuals it nearly reaches that ceiling: \sonnet{} reaches 72.5\% against a content-only 72.5\%.

\Cref{app:robust} reports three robustness analyses. The result does not depend on the key's table of manufacturer names, and no cell became exact by citing the wrong article. Still, a cited page that names the listed manufacturers can describe a different product, which is the costliest error for a purchasing reviewer.

Relaxing a second convention as well, the type rule, raises filtered \sonnet{} to 86.9\% (post hoc; \cref{app:robust}). Exact scores on real manuals therefore partly measure the grader's conventions rather than reading. No system gets more than 87\% of real-manual cells right, so a person still has to check every cell.

\paragraph{What this means.}
The grader served as the objective for the weights, the prompt and the post-processing. On generated projects, training was the change that mattered for the small model: it leads its own filtered version by 20.9 points, and matches the filtered frontier model at about $1/18$ of its inference cost. On real manuals, the filter costs almost nothing to run, yet it lifted \sonnet{} by 38.7 points and brought the untrained small model within 0.6 points of the trained one, at about the same cost per task; against that alternative, training shows little demonstrated advantage. Training is one way to optimise against a reward; changing the harness is another, and it also works on models that cannot be trained. A harness change of this kind cannot make a model read better; on generated projects, training did.

\begin{table}[t]
\centering
\small
\caption{The citation filter applied to every system: exact-cell accuracy before and after, pooled over cell-attempts. On real manuals, the untrained and trained models have eight attempts each. Dashes: not run.}
\label{tab:verifier}
\begin{tabular}{@{}lcccc@{}}
\toprule
 & \multicolumn{2}{c}{\textbf{Generated projects}} & \multicolumn{2}{c}{\textbf{Real manuals}} \\
\cmidrule(lr){2-3}\cmidrule(l){4-5}
\textbf{System} & Exact & + filter & Exact & + filter \\
\midrule
\haiku{} & 58.4 & 79.9 & 1.7 & 36.7 \\
\sonnet{} & 92.0 & \textbf{96.1} & 33.8 & 72.5 \\
\sonnet{}, clarified rules & -- & -- & 66.2 & 66.2 \\
\inkling{}, untrained & 70.5 & 75.6 & 35.0 & 78.8 \\
\inkling{}, trained & \textbf{96.5} & 96.5 & \textbf{79.4} & \textbf{80.0} \\
Production replica & -- & -- & 0.0 & 11.7 \\
\bottomrule
\end{tabular}
\end{table}

\section{Toward a Reward for Every Application}
\label{sec:vision}

This section is a proposal, not a result; none of it is evaluated here.

\paragraph{The reward is the lasting asset.}
In this study one grader did five jobs:
\begin{itemize}
  \item the benchmark;
  \item the training signal;
  \item the regression test for every checkpoint;
  \item the diagnostic that showed what training had improved;
  \item the objective for the harness: it judged the citation filter and the clarified prompt, and exposed the prompt's likely cost to reading (\cref{sec:verifier}).
\end{itemize}
Policies are cheap to replace: retraining took an hour, and base models improve every few months. A reward that captures what a customer means by ``right'' outlives every model trained against it. It pays off before any training, as the objective for the harness and a check on day one, and later as a training signal.

\paragraph{Only part of a reward can run at inference.}
The full reward needs a known answer: it scores manufacturers, type and flag against the key. The filter does not: it reuses one component of the reward, the per-page citation test, which checks an output against the documents alone. The lesson is therefore narrower than ``the grader works everywhere without training'', and more useful: \emph{the components of a training reward that need no answer key can also serve as inference-time validators.} Designing a reward with that split in mind, separating the components that need a key from those that do not, gives an application a check on day one and a training signal later.

\paragraph{The grader is the objective for the harness too.}
The harness around a model, its prompt, tools and post-processing, can be optimised against the same grader, as prompt and pipeline optimisers do against a metric~\citep{yang2024opro,khattab2024dspy}. Harness changes cost little, apply to models that cannot be trained, and can be tried before any training; training is then needed only where they are not enough, as on generated projects here. A harness change is also a readable diff that a person can review and roll back, while a trained adapter can be judged only by its behaviour on tests. We made our two harness changes by hand and ran no such search. A search would need what training needs: a held-out split, since a harness tuned on 20 real cells would fit them, and a shortcut audit, since a harness can exploit a grader as readily as a policy can. Its gains are also capped by what the model reads: a filter cannot fix content.

\begin{figure}[t]
\centering
\begin{tikzpicture}[
  font=\small,
  box/.style={draw, rounded corners=2pt, align=center, text width=3.9cm, minimum height=12mm, inner sep=3pt, fill=white},
  keep/.style={box, fill=gray!10},
  done/.style={box, draw=tmblue, very thick, fill=tmblue!7},
  part/.style={box, draw=tmblue, very thick, dashed, fill=tmblue!3},
  todo/.style={box, dashed},
  arr/.style={-{Stealth[length=2.2mm]}, thick},
  lbl/.style={font=\scriptsize, inner sep=1.5pt}
]
\node[keep] (app) at (0,0)     {Application\\[-1pt]\footnotesize schema, operations, permissions; users keep or fix answers};
\node[done] (env) at (5.6,0)   {Environment and tasks\\[-1pt]\footnotesize sandbox, generator with known answers};
\node[done] (rwd) at (11.2,0)  {Reward, versioned\\[-1pt]\footnotesize field-level credit, evidence rules, hard constraints};
\node[part] (acc) at (11.2,-2.4) {Acceptance tests\\[-1pt]\footnotesize oracle, shortcut library, held-out user decisions};
\node[done] (trn) at (5.6,-2.4) {Training\\[-1pt]\footnotesize specialised policies};
\node[done] (chk) at (5.6,-4.6) {Harness changes and checks\\[-1pt]\footnotesize key-free reward components on any model's output};
\draw[arr] (app) -- node[lbl, above]{reuse} (env);
\draw[arr] (env) -- node[lbl, above]{episodes} (rwd);
\draw[arr] (rwd) -- node[lbl, right]{candidate} (acc);
\draw[arr] (acc) -- node[lbl, above]{passes} (trn);
\draw[arr] (acc.south) |- node[lbl, pos=0.75, above]{key-free parts} (chk.east);
\draw[arr] (trn.west) -| node[lbl, pos=0.25, above]{serve} (app.south);
\draw[arr] (chk.west) -| ($(app.south)+(-0.6,0)$);
\draw[arr, dashed] (app.north) -- ++(0,0.55) -| node[lbl, pos=0.25, above]{keeps and fixes inform the next reward version (not built)} (rwd.north);
\end{tikzpicture}
\caption{A proposed pipeline from application to reward. Grey: the existing application. Solid blue: built by hand and used in this study. Dashed blue: partly built (the generator's oracle and shortcut checks; no test against users' decisions). Dashed arrow: not built. This is a design, not a claim that the pipeline is implemented or evaluated.}
\label{fig:pipeline}
\end{figure}
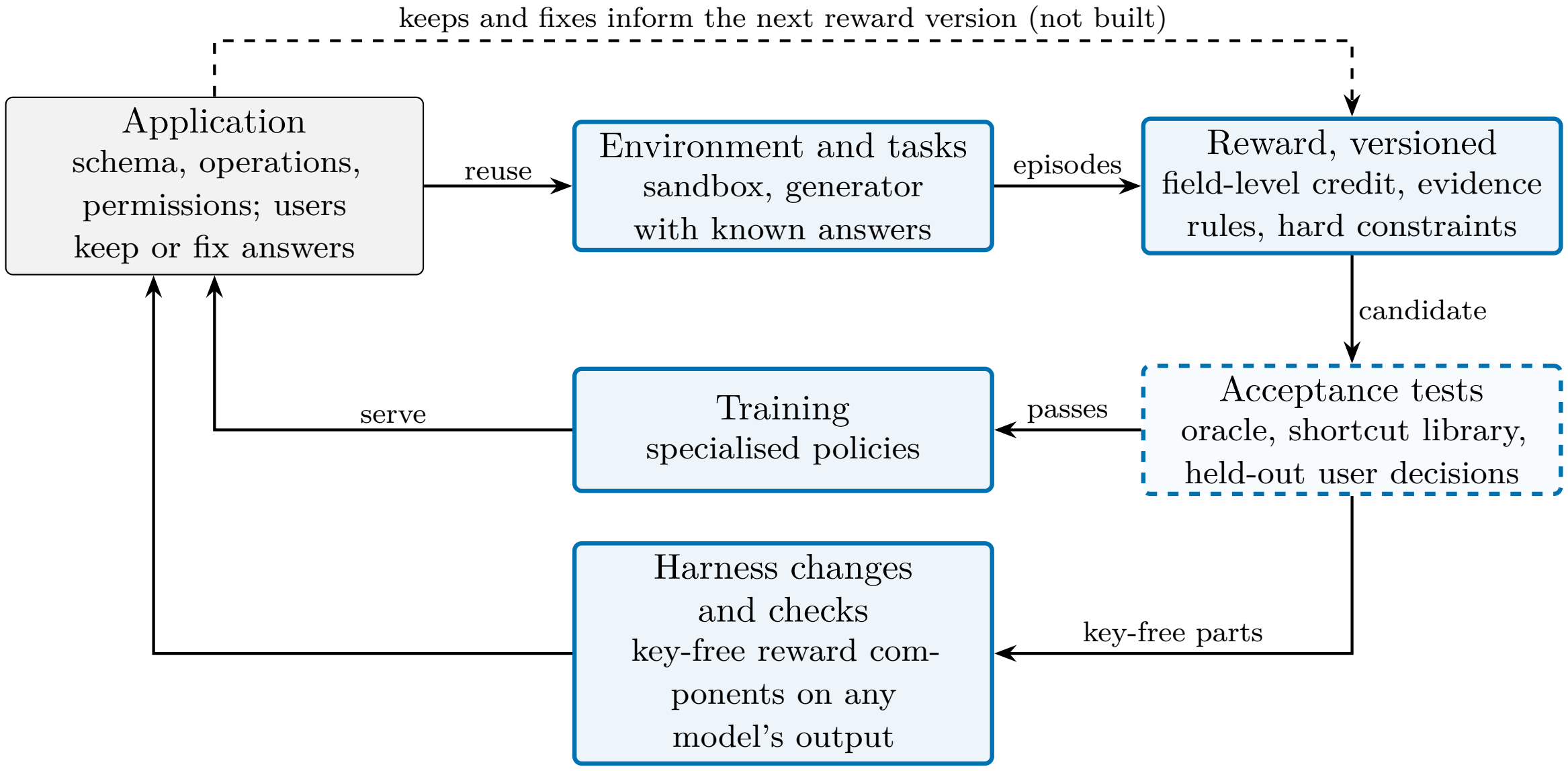

To make this routine, a platform that hosts many applications needs a way to produce such rewards for each of them, not one hand-built grader at a time (\cref{fig:pipeline}). The goal is for every application to become a gym, and for every gym to have a referee.

\paragraph{What generalises.}
Most of what we built by hand can be derived from what every application on a platform already declares (\cref{tab:factory}): its manifest (roles, permissions and fields that may never change), its record schema and data operations, and its log of what users keep and fix. Our six shortcuts show this. Each is an instance of a generic exploit that applies to any field of the same type: do nothing, copy the defaults, list everything, cite everything, stuff keywords, or always give the most likely answer. What remains per application is deciding what ``correct'' means for each field, writing the agent's tools, and generating tasks that users have not already reviewed.

\begin{table}[t]
\centering
\small
\caption{What a platform could derive automatically when it turns an application into an environment with a reward, and what still needs per-application work. This is a design, not an evaluated system.}
\label{tab:factory}
\begin{tabular}{@{}L{2.6cm}L{6.6cm}L{5.4cm}@{}}
\toprule
\textbf{Component} & \textbf{Derived from what every application declares} & \textbf{Needs per-application work} \\
\midrule
Environment & Record types, record operations and category questions, exported as they are & Agent tools, prompt and documents (new here); stubbing external services \\
Tasks with known answers & Replay of records users reviewed; a kept answer is a weak label & Generators for unseen cases (here, synthetic projects), which an LLM could draft \\
Grader & Partial credit by field type (sets, categories, dates, citations); an exact-match term; zero for writing protected fields; a tool budget & What ``correct'' means per field; weights; evidence rules such as our citation rule \\
Shortcut audit & A shared library of generic exploits (all six of ours are generic) & Exploits specific to the domain \\
Release & Pull request, automated acceptance tests, approval by the customer's designated approver, as for app versions & Reviewing what the tests cannot see \\
\bottomrule
\end{tabular}
\end{table}

\paragraph{Acceptance tests.}
A generated reward should be trusted only after it passes four tests:
\begin{enumerate}
  \item a scripted or human oracle scores 1.0 on tasks with known answers;
  \item every shortcut in the shared library stays below a cap (0.75 here);
  \item the reward agrees with users' held-out keep-or-fix decisions;
  \item a policy trained on it does better on past work than the current one.
\end{enumerate}
This study has only partial analogues: tests 1 and 2 are built into the generator's checks, so they hold by construction on generated projects, and test 4 was approximated with held-out generated projects rather than past work. Test 4 must also be scored by something other than the reward under test, or it is circular. Rewards that pass become versioned artefacts, reviewed, tested and released like application code.

\paragraph{Three levels of ``right''.}
This study trains against a reward, evaluates with closely related conventions, and uses one of them as a filter. That measures performance under a stated task definition, but it does not show that the output is more useful to a contractor. A reward can optimise the wrong definition of success, so correctness must be checked at three levels, each by something other than the reward under test:
\begin{itemize}
  \item \textbf{Grader compliance:} does the output satisfy the rules the grader encodes? Measured thoroughly here.
  \item \textbf{Task correctness:} did the model extract the right information from the documents? Measured here on a small real test with one annotator.
  \item \textbf{Business value:} does the output reduce reviewer time, purchasing risk and rework? Not yet measured.
\end{itemize}
The second and third levels are why a platform has to learn from users' corrections and from downstream outcomes, not only from a hand-written grader.

\paragraph{From hand-written to learned.}
Hand-writing worked here because the task has a crisp answer key. Most application tasks do not. For those, the grader itself can be learned from the event log, where every kept or fixed AI answer is a label from the people whose judgement defines ``right''~\citep{leike2018scalable,gao2024prelude}.

We are building a grader that predicts whether a user would keep an answer. It combines an LLM judge~\citep{zheng2023judging} with short natural-language rules (for example, ``an RFI that mentions BMS belongs to HVAC''), each with a learned weight. An LLM proposes new rules from the grader's errors, much as Eureka searches over reward code~\citep{ma2024eureka}. A new grader replaces the old one only if it passes the acceptance tests above.

\paragraph{A trained grader.}
In many organisations, much of what counts as ``right'' is never written down. It lives in people's heads, in habits and in past decisions spread across teams, and it is hard to turn into explicit rules. Users' corrections capture some of it anyway. A grader can therefore also be trained directly on those labels: a small model learns from the event log to predict, for each field, whether a user will keep the AI's answer or fix it. It needs no hand-written rules, and it can learn patterns that nobody has stated. It has three limits. It needs many labelled events before it is useful. Its judgement cannot be read, so a reviewer can check only how it scores, not what it rewards. And it learns the answers of the prompt and model version that produced its labels, so it must be retrained or checked again after every change.

\paragraph{Why train through a grader.}
The same labels could train the policy directly, with offline methods: supervised fine-tuning on users' corrections, as on human-written demonstrations~\citep{ouyang2022instructgpt}, and on the AI answers they kept, as in self-training on filtered model outputs~\citep{gulcehre2023rest,zelikman2022star}; direct preference optimisation (DPO)~\citep{rafailov2023dpo} on pairs of an AI answer and its correction; or KTO~\citep{ethayarajh2024kto} on single answers labelled kept or fixed. Offline objectives are bounded by their data. The policy is fitted to outputs that users have already reviewed, on inputs that have already occurred, so its improvement is limited by the coverage and quality of the labelled set. A grader removes this bound. Because it can score any output, it supports online methods such as GRPO~\citep{shao2024deepseekmath} and the group-relative policy gradient used in this study (\cref{sec:setup}), which sample new attempts and reward them, on logged inputs and on generated tasks at whatever scale compute allows. The policy is then limited by the reward rather than by the best answer in the data; in this study, training against the grader took a small model from 70.0\% to 96.5\% exact-cell accuracy on held-out generated projects. The same property carries the risk: errors and loopholes in the grader are optimised as strongly as its intended signal, and on real manuals the policy learned the grader's conventions rather than better reading (\cref{sec:real}). Offline training on labels has no reward to misspecify, and remains the baseline to beat.

\paragraph{Where this study fits.}
This study supplies the environment recipe, the first shortcut library, and generator checks that implement tests~1 and~2 on generated tasks; test~3 needs user data and remains to be built. It shows that, on these tests, a reward used as the objective for harness changes already delivers much of the value, before any training. It offers a testbed with known answers: the generator and hand-written grader can simulate users' keeps and fixes, and a grader learned from them can be checked for whether it recovers the true ranking and whether policies trained on it reach the same accuracy. And it supplies three working hypotheses. A reward should be dense and strict at once, which we have not yet tested by removing either. Its task distribution must keep pace with the learner (\cref{fig:dynamics}). And its conventions will be learned, so they must be the right ones (\cref{sec:real}).

\paragraph{Risks and status.}
A learned grader is a learned proxy, and optimising a learned proxy too hard degrades the true objective~\citep{gao2023overoptimization}; ensembles reduce this~\citep{coste2024ensembles}. User feedback is biased: people fix what they notice, they tend to accept automated defaults~\citep{parasuraman2010complacency}, and a model trained on its own accepted outputs can drift. In construction, a kept answer is also weak and delayed evidence. Manufacturer approval is settled at submittal review by the engineer of record, weeks later and outside the app. Labels should therefore be joined to such downstream outcomes where possible, and corrected for how feedback is collected~\citep{joachims2017unbiased}.

Training is per tenant. A model trained on a customer's logs or corrections is trained for that single customer and serves only them. Customer data is never used to train a general model that serves other customers. Training on a customer's logs also requires their consent and data governance. Rewards are scoped per customer too, since one contractor's master schedule and conventions are not another's. What is shared across customers is code: the environment recipe, reward templates and the library of generic shortcuts, none of which holds customer data. Whether one customer produces enough corrections to train both a grader and a policy is an open question. A shared factory also concentrates risk, because one flawed template repeats in every application built from it.

None of this pipeline is evaluated here. The natural next test is a second application, such as RFI triage, with a grader derived from its manifest.

\section{Limitations}
\label{sec:limitations}

Several of these are addressed by the experiments in \cref{sec:ongoing}.

\begin{itemize}
  \item \textbf{Small real test.} It has 20 cells in 13 tasks from 4 manuals, with keys from a single annotator, made-up master schedules for the flags and no addenda. Its intervals are wide, and wider still over manuals (\cref{app:setup}).
  \item \textbf{No equivalence test.} With 13 tasks, the real-manual comparisons cannot establish equivalence; an equivalence test with a margin fixed in advance~\citep{schuirmann1987tost,lakens2017equivalence} would need far more cells. The decision rule fixed in advance is a heuristic, not such a test.
  \item \textbf{Synthetic data.} Training and the main test use generated projects of about 36 pages. Real tasks expose 29--59 pages preselected from manuals of 651--1,665 pages, so search over a whole manual is not tested.
  \item \textbf{One schedule type.} We study only the PVF form of the equipment schedule. Schedules for pumps, fans, air handlers and plumbing fixtures share its structure, but their categories and size bands differ, and none is tested here.
  \item \textbf{Test set reused for validation.} The 16 generated test projects were also scored every five training steps, so they doubled as a validation set.
  \item \textbf{Test-informed and post-hoc choices.} The run-3 pool was designed after inspecting how run-2 checkpoints (steps 30 and 35) failed on the real manuals, and step 50 was selected on them. Reruns and several analyses were added after the main results and are marked post hoc. Every real-manual evaluation we ran is reported in \cref{tab:realfull}.
  \item \textbf{Weak ablations.} There is one seed per configuration, and runs 1 and 2 differ in learning rate, reward and task pool. No run removes partial credit or the citation rule, so the contribution of each grader component, and the reward-design hypotheses in \cref{sec:compound,sec:vision}, are argued, not measured.
  \item \textbf{Missing baselines.} There is no fine-tuning baseline on oracle trajectories~\citep{zelikman2022star,gulcehre2023rest}, so we cannot say whether RL was needed at all. Frontier models were run at medium effort only, and the clarified-rules prompt was tried with a single worked example.
  \item \textbf{The filter.} It tests one compliance condition, not correctness: a cited page that names the listed manufacturers can describe a different product. A production filter would need its own name matcher.
  \item \textbf{Harness changes made by hand.} We tried two harness changes, the filter and one clarified prompt; neither came from a search. We therefore do not show that a harness can be optimised against the grader, only that two hand-made changes, judged by it, helped. A search would need a held-out split and a shortcut audit of its own.
  \item \textbf{Simplified task.} The equipment type omits material, pressure class, end connections and lead-free requirements, and manufacturer lists are treated as closed. Error types are not separated, although listing an unapproved manufacturer costs a purchaser more than omitting an approved one.
  \item \textbf{Production measured by proxy.} The production pipeline was measured through a local replica, with \sonnet{} answering its questions. The production cost estimate covers whole sections, with gaskets and flanges, not the 29--59 preselected pages used here.
  \item \textbf{Cost accounting.} Costs are list prices for hosted inference. Training the final model (runs 2 and 3) cost about \$41, and the whole study about \$107 of compute (\cref{app:details}). Against \sonnet{}, the trained model saves about \$0.031 per real-manual task, so it pays back after about 1,300 tasks counting only the final model, or about 3,400 counting the whole study. Both figures exclude engineering time, serving the model outside Tinker, and human review. Against the filtered untrained model, training offers little demonstrated economic advantage at these prices: the two cost \$0.0027 and \$0.0029 per task, a difference within rounding.
  \item \textbf{Business value not measured.} Reviewer time, the cost that matters most, was not measured, and neither were purchasing errors or rework. We study one task.
  \item \textbf{Idealised model.} The model in \cref{sec:compound} assumes independent decisions, so it illustrates the mechanism rather than predicting magnitudes.
\end{itemize}

\section{Ongoing Work}
\label{sec:ongoing}

This report is the first from an ongoing study. Each experiment below targets a question it leaves open, and we will report the results together in a follow-up.
\begin{itemize}
  \item \textbf{A larger real test.} At least 100 cells from more manuals, keyed independently by two annotators with their agreement reported, and including addenda and contractors' own master schedules. At that size, an equivalence test with a margin fixed in advance becomes possible, and tasks can expose whole manuals rather than preselected pages.
  \item \textbf{Reward ablations.} Runs that remove partial credit, the exact-match term, the citation rule or the hard constraints one at a time, with three seeds per configuration and a validation set kept apart from the test set. These measure what each component contributes, and test the hypothesis that a reward must be dense and strict at once (\cref{sec:compound,sec:vision}).
  \item \textbf{Baselines without RL.} Supervised and rejection-sampling fine-tuning on oracle trajectories at matched compute~\citep{zelikman2022star,gulcehre2023rest}, and frontier models at higher reasoning effort, on the same tests. These show whether RL was needed.
  \item \textbf{Corrected conventions.} Retraining with the four open conventions of \cref{sec:grader} fixed. \Cref{sec:real} shows that a policy learns the reward's conventions; this tests whether, with the right ones, training also improves content on real manuals.
  \item \textbf{More schedules and a second application.} The same recipe on pump, fan and air-handler schedules, which share the PVF form's structure, and on an application of a different shape, such as RFI triage, with a grader derived from its manifest.
  \item \textbf{A grader learned from feedback.} With the generator simulating users' keeps and fixes, we test whether a learned grader recovers the hand-written grader's ranking, and whether policies trained on it reach the same accuracy (\cref{sec:vision}).
\end{itemize}

\section{Conclusion}

A deployed application defines enough of its task to anchor an RL environment. The reward still has to be built, and it shapes what training reinforces.

Trained for about an hour against a dense, strict and audited grader, a small open model matched a frontier model on generated equipment schedules, with or without a citation filter on the frontier model, at a small fraction of the inference cost. On real manuals its gain was in what the grader enforced most strictly, citing pages that name the listed manufacturers; as far as 20 cells can tell, its content accuracy did not change. The same rule, applied as a filter, recovered nearly all of that gain for the untrained model and lifted \sonnet{} by 38.7 points; the grader's component scores showed that a clarified prompt fixed \sonnet{}'s citations at a likely cost to its reading. A filter can only recover cells whose content is already right. Which properties of the grader were necessary for training is the next experiment, and we will report it with a larger real test in a follow-up (\cref{sec:ongoing}).

Rewards are therefore worth building before any training. A good grader is the objective for the whole system: for the harness around any model from the day it exists, with its key-free components as checks on that model's output, and for the weights where training matches the work. If platforms can derive environments and audited rewards from what applications already declare, and learn the rest from the corrections users already make, every application becomes both a place where models learn the work and a check on whoever does it.

\section*{Data, Privacy and Competing Interests}
No customer data was used. In deployment, any training on customer data would be per tenant: the resulting model serves only that customer, and no customer's data is used to train a model offered to others. Practice and the main test use generated projects with invented manufacturer names. The real-document test uses public manuals distributed with AEC-Bench. The authors are employees of Pelles AI, which develops the application studied here and may benefit commercially from the results.

\section*{Code and Data Availability}
The environment, project generator, grader and episode logs are not released with this version. The real-manual test uses public manuals distributed with AEC-Bench~\citep{mankodiya2026aecbench}; \cref{app:setup} describes how its answer keys were made.

\section*{Use of AI Tools}
Apart from the Claude models evaluated as baselines, the authors used Claude (Anthropic) to help draft and edit the text and to write analysis and figure scripts. The authors checked every reference, number and claim and take full responsibility for the content.

\bibliographystyle{plainnat}
\bibliography{references}

\appendix
\small

\section{Evaluation Details and Statistics}
\label{app:setup}

\paragraph{Training settings.}
\begin{itemize}
  \item \textbf{Sampling:} temperature 1.0 and thinking effort 0.2, with at most 4,096 tokens per turn and trajectories capped at 60,000 tokens.
  \item \textbf{Update:} advantages are not divided by the standard deviation. The update is the cookbook's unclipped importance-sampling policy gradient, run synchronously with one optimiser step per batch.
  \item \textbf{Optimiser:} Adam ($\beta_1 = 0.9$, $\beta_2 = 0.95$, $\epsilon = 10^{-8}$), with no weight decay, learning-rate schedule or KL penalty.
  \item \textbf{Software:} tinker 0.39.2 and tinker-cookbook 0.7.1.
  \item \textbf{Task pools:}
  \begin{itemize}
    \item run 1 sampled from the 210-project first set;
    \item run 2's pool has 2,034 row tasks from 340 projects: 140 of the 210 first-set projects (dropping easy projects and tasks run 1 found too easy or too hard) and all 200 of the second set;
    \item run 3's has 2,430 tasks: the 300 MasterSpec-style projects plus 500 tasks replayed from run 2;
    \item a short arm with v2 at $5\times10^{-5}$ ran for 10 steps and is not analysed.
  \end{itemize}
\end{itemize}

\paragraph{Generated test set.}
\Cref{tab:main} reports the mean of per-episode exact rates. \Cref{tab:verifier} pools cell-attempts (488 per system); the two differ by at most 0.7 points. Intervals are paired bootstrap intervals over the 16 projects~\citep{efron1993bootstrap}. These projects were also scored every five steps, so they doubled as a validation set~\citep{dwork2015reusable}.

\paragraph{Baselines.}
The Claude models were called at effort ``medium'' with no thinking parameter. They thought by default: thinking blocks appear in 127 of 128 (\sonnet{}) and 128 of 128 (\haiku{}) generated-project episodes, and their reported costs include those tokens. Claude costs use list prices with prompt caching. \inkling{} was evaluated at temperature 1.0 and effort 0.2, with up to 8,192 tokens per turn. Tinker list prices are \$0.15 per million prefill tokens and \$0.50 per million sampled tokens.

\paragraph{Real manuals.}
\begin{itemize}
  \item \textbf{Text:} extracted with \texttt{pdftotext -layout}, with no OCR.
  \item \textbf{Keys:} written to file 30 seconds before the first model run and never changed.
  \item \textbf{Master schedules:} made up, one per system; 9 of the 20 cells depart from them.
  \item \textbf{Attempts:} every system first got three attempts per task. \sonnet{} and step 50 then got five more. The untrained model and step 55 were rerun with eight seeded attempts; these reruns were planned after the first results were known.
  \item \textbf{Step 30:} run 2's step-30 checkpoint was evaluated alongside step 35 (three attempts) and omitted from earlier drafts. We re-graded its logged episodes with the unchanged grader for this version; it adds no model calls. The step-35 grades, re-derived the same way, match those reported.
  \item \textbf{Speed:} the untrained model took 45.7\,s per task in its first run and 31.4\,s in its rerun, so time differences between runs are within run-to-run variation.
  \item \textbf{Lenient accuracy:} counts manufacturers and type only. It accepts a type description that also names a second term, and splits strings that name several manufacturers.
  \item \textbf{Intervals:} paired bootstrap over the 13 tasks, with a two-level bootstrap over manuals and then tasks as a check (10,000 resamples each)~\citep{miller2024errorbars}.
  \item \textbf{Replay check:} replaying each logged episode's tool calls reproduced the grades of all 382 episodes of the first real-manual evaluation exactly.
\end{itemize}

\paragraph{Decision rule.}
The rule was fixed before the clarified-rules run and the step-55 rerun. If the trained model's lead over the best of \sonnet{} with the filter, \sonnet{} with clarified rules, or both, had a task-level 95\% interval above zero, training improved accuracy beyond what the rule recovers; otherwise the rule recovers the gain. The best alternative was \sonnet{} with the filter, and the interval spans zero. This is a decision heuristic: a lead that is not significant has not been shown to be small. The filter re-grades episodes logged earlier, whose content-only scores, and hence its ceiling, were already known.

\paragraph{Precision of the key comparisons (post hoc).}
\begin{itemize}
  \item \textbf{Trained vs untrained plus filter, real manuals} (eight attempts each). The 90\% interval of the difference is [$-6.3$, 7.5] over tasks, and the 95\% interval over manuals and tasks is [$-10.7$, 11.1]. Differences larger than about 7.5 points fall outside the 90\% interval over tasks, and larger than about 11 points outside the 95\% interval over manuals and tasks. With both models filtered, the difference is +1.3 ([$-6.6$, 9.2]).
  \item \textbf{Trained vs \sonnet{} plus filter, real manuals.} The 90\% interval is [$-9.7$, 24.1]. With a bootstrap standard error of about 10 points, a true gap of 20 points would be detected only about half the time, and one of 29 points about 80\% of the time. This comparison cannot rule out a moderate advantage for either model.
  \item \textbf{Trained vs \sonnet{} plus filter, generated projects.} The 90\% interval is [$-1.6$, 2.4].
\end{itemize}
These describe precision; they are not equivalence tests with margins fixed in advance~\citep{schuirmann1987tost,lakens2017equivalence}.

\begin{table}[h]
\centering
\small
\caption{Full real-manual results, pooled over cell-attempts. The untrained model and step 55 were evaluated twice: three attempts, then a rerun of eight. Step 30 is run 2's checkpoint, evaluated alongside step 35 and re-graded from its logs for this version. $^\dagger$Selected on this test. $^\ddagger$Replica of the production pipeline, with \sonnet{} answering questions. Dashes: not measured.}
\label{tab:realfull}
\setlength{\tabcolsep}{3.8pt}
\begin{tabular}{@{}lccccccc@{}}
\toprule
\textbf{System} & \hd{Attempts\\/ task} & \hd{Exact\\(\%)} & \hd{Content-\\only (\%)} & \hd{Lenient\\(\%)} & \hd{Valid\\page (\%)} & \hd{Cost\\/ task} & \hd{Time\\/ task} \\
\midrule
\haiku{} & 3 & 1.7 & 36.7 & 83.3 & 38.3 & -- & -- \\
\sonnet{} & 8 & 33.8 & 72.5 & 86.9 & 48.8 & \$0.034 & 11.3\,s \\
\sonnet{}, clarified rules & 8 & 66.2 & 66.2 & 81.2 & 100 & \$0.030 & 9.8\,s \\
\inkling{}, untrained (first) & 3 & 28.3 & 81.7 & 85.0 & 41.7 & \$0.0029 & 45.7\,s \\
\inkling{}, untrained (rerun) & 8 & 35.0 & 81.9 & 85.0 & 46.2 & \$0.0029 & 31.4\,s \\
\inkling{}, step 30 & 3 & 55.0 & 68.3 & 71.7 & 81.7 & -- & -- \\
\inkling{}, step 35 & 3 & 58.3 & 70.0 & 70.0 & 85.0 & -- & -- \\
\inkling{}, step 50$^\dagger$ & 8 & 77.5 & 80.6 & 80.6 & 96.2 & \$0.0025 & 28.0\,s \\
\inkling{}, step 55 (first) & 3 & 71.7 & 71.7 & 71.7 & 100 & -- & -- \\
\inkling{}, step 55 (rerun) & 8 & 79.4 & 80.6 & 80.6 & 98.1 & \$0.0027 & 24.3\,s \\
\inkling{}, step 55 (all) & 11 & \textbf{77.3} & -- & -- & 98.6 & -- & -- \\
Production replica$^\ddagger$ & 3 runs & 0.0 & 11.7 & 63.3 & 0.0 & -- & -- \\
\bottomrule
\end{tabular}
\end{table}

\section{Robustness of the Filter}
\label{app:robust}

\paragraph{Name matching.}
We tried a filter that ignores the key's table of manufacturer names, keeping a page only if a listed name appears on it exactly as the model wrote it. It gives identical results for every real-manual system, and differs on a single \haiku{} cell on generated projects. The table itself lists only the 37 manufacturers in the keys, and was frozen with them before any model output.

\paragraph{Citation support.}
On real manuals, 83--89\% of the citations the filter keeps are among the key's source pages for the cell; on generated projects, over 99\%. The rest are pages of look-alike product articles, which name the listed manufacturers but describe a different product. All 109 cell-attempts with such a citation (\sonnet{}, \sonnet{} with clarified rules, the untrained model, step 50 and step 55) had the wrong manufacturers anyway, so none became exact through the filter. To a purchasing reviewer, though, such a cell is a wrong list that a citation appears to support.

\paragraph{The ceiling.}
Filtered exact accuracy can rise to a system's content-only accuracy but never above it. On real manuals it nearly reaches that ceiling:
\begin{itemize}
  \item \sonnet{}: 72.5\% filtered, against 72.5\% content-only;
  \item the untrained model: 78.8\% against 81.9\%;
  \item the trained model: 80.0\% against 80.6\%.
\end{itemize}

\paragraph{A second convention (post hoc).}
The type check fails a description that names a second equipment type, such as ``ball or plug type''. Relaxing it on top of the filter gives these real-manual scores:
\begin{itemize}
  \item \sonnet{}: 86.9\%;
  \item \haiku{}: 80.0\%;
  \item the untrained model: 78.8\%;
  \item the trained model: 80.0\%.
\end{itemize}
This relaxation was decided after the fact and has no interval. It may also reward hedged descriptions, so we do not claim that any one system reads best.

\section{Supplementary Tables}
\label{app:details}

\begin{center}
\captionof{table}{Exact-cell accuracy (\%) on the held-out generated projects at each saved checkpoint (mean of per-episode rates).}
\begin{tabular}{@{}lcccccccccccc@{}}
\toprule
\textbf{Step} & 0 & 5 & 10 & 15 & 20 & 25 & 30 & 35 & 40 & 45 & 50 & 55 \\
\midrule
Run 1 & 70.0 & 68.8 & 70.0 & 71.0 & 70.3 & 72.6 & 71.2 & & & & & \\
Runs 2--3 & 70.0 & 76.3 & 80.1 & 86.4 & 90.8 & 95.1 & 96.9 & 96.1 & 95.3 & 94.1 & 96.7 & 96.5 \\
\bottomrule
\end{tabular}
\end{center}

\begin{center}
\captionof{table}{Real-manual episodes with no exact cell, by cause (first evaluation, plus later attempts for \sonnet{} and step 50). ``Content'' means manufacturers, type and flag. No episode wrote to a protected record or made a malformed tool call.}
\begin{tabular}{@{}lccccc@{}}
\toprule
\textbf{System} & \hd{No exact\\cell} & \hd{Budget\\used up} & \hd{Citation\\only} & \hd{Content\\only} & \textbf{Both} \\
\midrule
\haiku{} & 38 / 39 & 0 & 16 & 10 & 12 \\
\sonnet{} & 74 / 104 & 0 & 46 & 8 & 20 \\
\inkling{}, untrained & 28 / 39 & 0 & 24 & 1 & 3 \\
\inkling{}, step 35 & 13 / 39 & 0 & 1 & 7 & 5 \\
\inkling{}, step 50 & 9 / 104 & 1 & 0 & 7 & 1 \\
\inkling{}, step 55 (first run) & 7 / 39 & 1 & 0 & 6 & 0 \\
\bottomrule
\end{tabular}
\end{center}

\paragraph{Projects actually trained on.}
Run 1 trained on 196 distinct projects, run 2 on 287 and run 3 on 239 (177 of them MasterSpec-style).

\paragraph{Compute.}
At list prices, training cost \$31.35 (run 1), \$11.29 (the $5\times10^{-5}$ arm), \$26.22 (run 2) and \$14.86 (run 3); checkpoint evaluations \$6.56, untrained-model evaluations \$0.85 and the Claude baselines about \$12; and the experiments of \cref{sec:verifier} \$3.71: about \$107 in all. Training the final model (runs 2 and 3) cost \$41.08 of that. Building the environment and running the study took about one day.

\end{document}